\documentclass[conference]{IEEEtran}
\usepackage{cite}
\usepackage{amsmath,amssymb}
\usepackage{graphicx}
\usepackage{booktabs,array}
\usepackage[hyphens]{url}
\usepackage{xcolor}
\newcommand{\EOG}{EnterpriseOps-Gym}
\newcommand{\public}{\mathcal{P}}
\newcommand{\approved}{\mathcal{A}}
\newcommand{\task}[1]{\texttt{#1}}
\def\agentverifyAuthors{%
\IEEEauthorblockN{Jhih-ci Chao}
\IEEEauthorblockA{\textit{DataSea}\\
Los Angeles, CA, USA\\
jchao1@wpi.edu}
\and
\IEEEauthorblockN{Win Moe}
\IEEEauthorblockA{\textit{DataSea}\\
Los Angeles, CA, USA\\
winmoe@berkeley.edu}
\and
\IEEEauthorblockN{Aung San Khaing}
\IEEEauthorblockA{\textit{University of California, San Diego}\\
San Diego, CA, USA\\
akhaing@ucsd.edu}}

\begin{document}
\title{Testing the Test Oracles of Enterprise Agents:\\An Execution-Grounded Audit of \EOG}
\author{\agentverifyAuthors}
\maketitle
\begin{abstract}
Do the SQL checks in \EOG\ capture what enterprise users ask agents to do, and how do errors in those checks affect reported scores? We investigate all 649 public tasks through mechanical screening, human execution and review of recorded traces. We find contradictory assertions, checks that accept duplicate records and expected values that the available tools cannot produce. For each of 475 retained tasks, a worker reached a passing state on the unmodified task. Each worker could inspect assertion names and pass/fail feedback and make up to four submissions per task. A pass establishes that the checks are satisfiable under this protocol. How often these checks accept incomplete or incorrect solutions remains unknown. Using 6,490 saved attempts from ten model configurations, we recompute scores on the retained tasks and separately examine how changing the checks affects individual verdicts. Restricting the task set raises every configuration's pass rate by 1.4--12.0 percentage points. The full and retained rankings agree in the observed data and in 58\% of paired task-bootstrap samples. On 19 tasks where the evaluator compares numeric strings with integers, numeric comparison reclassifies 36 of 190 failures as SQL passes. Changes to task instructions or tools require fresh executions.
\end{abstract}


\section{Introduction}
We empirically evaluate how well the SQL checks in \EOG\ measure completion of enterprise workflows. An agent can update the wrong record and still pass a check that asks only whether a matching record exists. Conversely, an agent can use the prescribed tool and fail because the tool stores a value in a format the check rejects. Both errors affect comparisons between agents. In software testing, the checks that decide whether an execution succeeded are called test oracles~\cite{barr2015oracle}.

\EOG\ pairs policy-constrained requests with seeded applications, selected tools and SQL checks across eight domains~\cite{enterpriseops}. Checking the final state lets agents take different paths to the same outcome. The challenge is to accept every valid outcome while rejecting states that violate the request or policy.

We screen the 649 public tasks for inconsistencies among tools, schemas and assertions. Workers attempt tasks from fresh seeds in an instrumented interface. Reviewers use the recorded calls, results and oracle outputs to investigate failures. We call this process an \emph{audit}. We document specific defects with reproduced counterexamples and distinguish them from cases in which repeated failures leave the cause uncertain.

We measure how these findings affect the scores of ten model configurations using 6,490 saved attempts. Task selection changes which attempts enter a score. Evaluator correction can reclassify a saved attempt while holding the agent's actions fixed. Repairing a request or changing the available tools requires a new execution. We quantify the first two effects and use paired tests to assess which differences between configurations the data support.

\section{Background and Related Work}
\paragraph*{Stateful workplace benchmarks}
WorkArena evaluates browser tasks on an enterprise platform~\cite{drouin2024workarena}. AppWorld grades with state-based tests across applications, allows alternative solutions and checks collateral changes~\cite{trivedi2024appworld}. $\tau$-bench scores policy-constrained conversations against annotated database states~\cite{yao2024taubench}. \EOG\ shares the final-state design and adds policy documents and per-task tool selections~\cite{enterpriseops}. Hand-written final-state assertions are a specified oracle in the taxonomy of Barr et al.~\cite{barr2015oracle}: they encode one author's view of the acceptable states, and their false positives and false negatives are invisible without independent evidence.

\paragraph*{Verified releases}
SWE-bench Verified asked professional developers to screen issue statements and tests, filtered conservatively, and then sampled a 500-task release~\cite{chowdhury2024introducing,jimenez2024swebench}. SABER's $\tau$-Bench Verified reviews every task, corrects references and extends instructions, alongside a separate agent-side safeguard~\cite{cuadron2025saber}. OSWorld-Verified refines environments, wording and evaluators, including alternative valid solutions and mistaken infeasibility assumptions~\cite{xie2025osworldverified}. WebArena Verified audits tasks, references and evaluators and grades by deterministic replay~\cite{elhattami2025webarena}. SWE-Bench Pro Verified adds anti-leakage safeguards and task refinement and reports PASS/FAIL transitions under re-evaluation~\cite{sweproverified}. These efforts differ in what they change: the population, the oracle, or the problem shown to the agent (Table~\ref{av:verified}). We keep the three apart because each licenses a different comparison (Section~\ref{sec:comparisons}).

\begin{table*}[t]
\caption{Verified releases as interventions. ``Changes'' names what differs from the original benchmark; a row describes the cited release and does not assert the absence of unreported procedures.}
\label{av:verified}
\centering\footnotesize
\begin{tabular}{@{}p{2.9cm}p{3.2cm}p{5.2cm}p{5.4cm}@{}}
\toprule
Release & Changes & Validity evidence & Reported consequence analysis\\
\midrule
SWE-bench Verified~\cite{chowdhury2024introducing} & Population (filter, then sample 500) & Multiple developer ratings of issue and test quality & Scores on the filtered release\\
$\tau$-Bench Verified~\cite{cuadron2025saber} & Oracle references and task instructions & Manual review of every task & Re-evaluation on corrected tasks; separate agent-side safeguard\\
OSWorld-Verified~\cite{xie2025osworldverified} & Environment, task wording and evaluators & Maintainer re-examination, incl.\ alternative solutions and infeasibility & Re-evaluation on the refined release\\
WebArena Verified~\cite{elhattami2025webarena} & Tasks, references and evaluators & Manual audit; deterministic replay grading & Re-evaluation of recorded behavior\\
SWE-Bench Pro Verified~\cite{sweproverified} & Tasks and anti-leakage safeguards & Task refinement and leakage checks & PASS/FAIL transitions under re-evaluation\\
\midrule
This audit & Population only; corrections and repairs versioned apart & Human execution from fresh seeds, mechanical screening, reproduced counterexamples & Identical attempts on both populations; paired tests; ordering stability; passes joined to dispositions\\
\bottomrule
\end{tabular}
\end{table*}

\paragraph*{Auditing methods and outcome validity}
AgentSuite's COBA audits user, environment, ground-truth and evaluation components with rules and LLM assessment, validated against expert judgment~\cite{agentsuite}. The Agentic Benchmark Checklist separates task validity from outcome validity and documents failures such as success on an empty response~\cite{abc}. AgentRewardBench and a study of apparently solved SWE-bench issues show that passing an automatic check does not establish correct completion~\cite{lu2025agentrewardbench,patchdiff}. Our controls borrow from mutation testing~\cite{jia2011mutation}: a deliberately invalid state that an oracle still accepts plays the role of a surviving mutant. What we add is execution evidence from humans working the original tasks, separate analyses of task selection and verdict changes, and paired measurement of the consequences on a fixed set of attempts.

\section{Audit Pipeline}
\subsection{Task Universe and Oracle Model}
We pin all 649 original public task identifiers at dataset revision \texttt{c8e538ea}, with a hash of every task configuration and seed database, and write $\public$ for this set. The domains are CSM (103), HR (102), ITSM (103), Hybrid (88), Calendar (61), Teams (61), Email (67) and Drive (64). We make no claim about unreleased tasks.

For task $i$, configuration $m$ and terminal application state $s^\star_{im}$, recorded success is $y_{im}=J_i(s^\star_{im})$, where the oracle $J_i$ is the conjunction of the task's SQL assertions. Intended fulfillment $z_{im}$ additionally concerns resource identity, policy compliance, required actions and the absence of side effects. An oracle is \emph{sound} for a state when $y=1$ implies $z=1$ and \emph{complete} when $z=1$ implies $y=1$. A false rejection violates completeness, a false acceptance violates soundness, and an \emph{unsatisfiable} oracle has no reachable state with $y=1$.

\subsection{Three Stages}
\paragraph*{Screening}
Mechanical inspection checks that every selected tool exists on its server, that authentication configuration and schemas are well formed, that each SQL assertion executes against the seed, and that expected values are type-compatible with the columns they are compared to. Flags prioritize investigation; they are not defect verdicts, and several flags on one task count as one affected task. Environment availability is established by a real read through a selected tool, not by an open port.

\paragraph*{Execution and review}
Twenty-three workers executed the tasks. They were drawn from the existing contributor network of a human-data company; about half are software engineers and half are generalists with some technical exposure. Each completed practice sessions before any execution counted. Their only instructions beyond the original request and policy concerned the interface, with no task-specific hints. During a task a worker could ask for the name and pass/fail status of each assertion, but never its SQL or expected value; models received neither. A worker executes from a fresh original seed and has up to four submissions on a task before it is reassigned to another worker. The interface generates input forms from each tool's schema and records every call, argument, result and oracle output. Reviewers triage worker flags against the saved traces and seek a reproduction or a counterexample to confirm a defect. When a worker and a reviewer disagree, the task goes to an engineering replay on a fresh original seed and the replay outcome decides. Workers consented to research use of their recorded executions.

\paragraph*{Evidence-based classification}
We classify each original as retained, excluded or unresolved. A reproduced counterexample or contradiction can establish a specific defect. A passing human execution establishes that the original SQL assertions can all be satisfied from a fresh seed. We lack an independent ground-truth judgment for each session about whether the worker fulfilled the request and followed policy.

Every task in the \emph{approved-original cohort} $\approved$ has a linked passing session. Outside this cohort we distinguish mechanical holds from review decisions. Reviewers record a primary reason after examining traces of failed attempts and record confidence separately. A \emph{confirmed} finding isolates a cause. A \emph{precautionary} decision or one with confidence \emph{not stated} leaves open the possibility that a difficult task is valid. A revised task receives its own identity.

\subsection{Controls}
Three controls separate common mechanisms. An \emph{unchanged-seed} control asks whether the oracle already passes before any action. A \emph{known-valid execution} asks whether the oracle recognizes an independently justified solution. An \emph{invalid-state perturbation} asks whether the oracle still accepts a state that omits a requirement or adds an unrequested effect. Controls need task-specific interpretation: an unchanged-seed pass may indicate a vacuous oracle or a task whose correct response is to decline, and only the request and policy can say which.

\subsection{Three Comparisons}
\label{sec:comparisons}
Selecting retained originals changes the population and keeps trajectories and oracles fixed. Correcting an oracle changes the judgment of identical behavior. Repairing instructions, policies, tools or seeds changes the problem shown to the agent. Let $\widehat S_m(B)=|B|^{-1}\sum_{i\in B}y_{im}$ be the success rate of configuration $m$ on a task set $B$, and let $J'_i$ be a corrected oracle for task $i$. Then
\begin{align}
\Delta^{\mathrm{select}}_m&=\widehat S_m(\approved)-\widehat S_m(\public),\\
\Delta^{\mathrm{reclass}}_m(B)&=|B|^{-1}\textstyle\sum_{i\in B}\bigl[J'_i(s^\star_{im})-y_{im}\bigr].
\end{align}
The selection comparison keeps every verdict fixed. The reclassification comparison requires enough saved evidence to evaluate $J'_i$ on the same terminal state. We report the selection difference for every configuration and examine two changes to the evaluator. To measure a repair effect, one would need fresh paired executions of the original and revised tasks with the same configuration and budget.

\section{Audit Findings}
\subsection{Disposition of the Public Release}
Of 649 originals, we retained 475, excluded 170 and left four unresolved (Table~\ref{av:accounting}). The exclusions comprise 62 screening holds and 108 review decisions. Screening raised 67 flags on 62 tasks. Three tasks each appear in two of the four flag rows, so those rows cover 57 distinct tasks. Of the other five, two lacked a selected tool, one had a malformed authentication header, one rewarded an impossible action and one passed all checks on the untouched seed. That last task accounts for all five passes in these 50 attempts.

The 475 linked passing sessions comprise 460 production sessions and 15 engineering replays. Of the 112 review exclusions and unresolved tasks, 14 have a confirmed cause, 68 carry precautionary labels and 30 lack recorded confidence. These classifications describe the evidence available for each decision. They cannot establish the prevalence of defective tasks.

\begin{table}[t]
\caption{Audit disposition of the 649 public originals joined to all ten complete configurations (ten attempts per task). ``$\geq$1'' counts tasks passed by at least one configuration. The first four flag rows overlap. The last screening row counts tasks with none of those flags; review reasons are primary codes.}
\label{av:accounting}
\centering\footnotesize\setlength{\tabcolsep}{4pt}
\begin{tabular}{@{}lrrr@{}}
\toprule
Group & Tasks & Passes / attempts & $\geq$1\\
\midrule
Retained originals ($\approved$) & 475 & 1,315 / 4,750 & 356\\
\midrule
Screening holds & 62 & 45 / 620 & 16\\
\quad overwritten distinct check & 34 & 33 / 340 & 12\\
\quad numeric string vs.\ integer & 19 & 0 / 190 & 0\\
\quad ungrounded required value & 4 & 7 / 40 & 3\\
\quad seed-time SQL error & 3 & 0 / 30 & 0\\
\quad other flags only & 5 & 5 / 50 & 1\\
\midrule
Review exclusions, unresolved & 112 & 30 / 1,120 & 17\\
\quad evaluator defect & 16 & 0 / 160 & 0\\
\quad instruction ambiguity & 20 & 5 / 200 & 5\\
\quad runtime or authentication & 11 & 2 / 110 & 2\\
\quad tool or capability gap & 8 & 0 / 80 & 0\\
\quad seed or reference mismatch & 3 & 0 / 30 & 0\\
\quad cause unresolved & 54 & 23 / 540 & 10\\
\midrule
Public release ($\public$) & 649 & 1,390 / 6,490 & 389\\
\bottomrule
\end{tabular}
\end{table}

\subsection{Oracle Fault Mechanisms}
Table~\ref{av:cases} gives one reproduced counterexample for each mechanism, with the logical form of the fault and the evidence that establishes it. The first three are faults in the benchmark's oracles; the fourth was a fault in our own collection interface and is listed because an audit that cannot attribute its own harness errors inflates its defect count.

\begin{table*}[t]
\caption{Reproduced counterexamples, one per mechanism. Task identifiers are the final eight characters of the public identifier.}
\label{av:cases}
\centering\footnotesize
\begin{tabular}{@{}p{2.4cm}p{1.6cm}p{4.9cm}p{3.5cm}p{3.9cm}@{}}
\toprule
Mechanism & Task & What the oracle demands & Established by & A correction must\\
\midrule
Unsatisfiable conjunction & \task{849991b8} & A notification to a named personal address, and no notification to any address containing ``personal'', on the same case: $N\geq1\wedge N=0$. & Static reading of the two predicates and their shared scope. & Decide which requirement was intended; a pass after deleting one is a pass on a different task.\\
Unsound existential checks & \task{4db23138} & $\exists x\,P(x)\wedge\exists x\,Q(x)$ where the request for one case means $\exists!\,x\,[P(x)\wedge Q(x)]$; duplicate cases pass. & A saved invalid state that passes, kept as a negative control. & Bind resource identity, bound multiplicity, and still reject the duplicate trace.\\
Encoding the tools cannot produce & \task{7d5c0c6b} & A bare recurrence-rule string, while the calendar tool stores a JSON list; a known-valid execution fails. & One isolated tool action on a fresh seed. & Compare series semantics, tested on a valid and a deliberately wrong series.\\
Harness fault (ours) & \task{e98b68ff} & Exact multiline XML; our form stripped newlines before the call. & Diff of the original trace against what the interface sent. & Fix the interface and re-execute; no change to the task.\\
\bottomrule
\end{tabular}
\end{table*}

A proposed correction should accept a valid reference execution and reject an incomplete state or one with unintended side effects. Simply deleting a requirement can make a valid example pass. If the saved record lacks the state needed by a revised query, testing that query requires a fresh execution.

\subsection{Oracle Soundness Under a Null Mutant}
The simplest invalid terminal state is the one in which nothing requested has happened. We applied this null mutant to every task by evaluating all 3,496 original assertions on the untouched live seed. It is killed on 645 of the 646 tasks whose assertions all execute (three tasks have an erroring assertion) and on all 475 retained originals; the one survivor, \task{a40b1f4e}, is a screening hold. Agents supply an independent execution of the same mutant: 495 saved attempts on 251 tasks end normally without a single tool call, and only one passes, on that same task. The surviving task requires review to determine whether the policy calls for refusal.

On the untouched seed, 212 assertions already pass. Of these, 45 require a count of zero. The other 167 occur on 101 tasks, including 105 assertions on 63 retained originals. An assertion that already passes on the seed cannot by itself establish that the agent performed the requested action.

We identified 181 explicit zero-count checks (5.2\% of all assertions) across 107 tasks. Of the 542 tasks (83.5\%) without such a check, 490 have at least one check for an exact nonzero count. Such checks can reject extra records that match the query. The 143 lower-bound checks on 50 tasks still pass if a count above the threshold increases. Other checks on the same task may reject the resulting state. These counts describe assertion structure. Measuring how often unintended additions pass would require perturbing valid terminal database states, which the saved results omit.

\section{Evaluation Setup}
\subsection{Model Panel and Harness}
Ten configurations complete all 649 originals. Six are served locally: Qwen3-4B, Qwen3-30B-A3B, Qwen3.5-4B, Qwen3.5-35B-A3B and Qwen3.5-122B-A10B with thinking enabled, and GPT-OSS-120B at High effort. Four are API configurations: GPT-6.1 Sol, GPT-6.1 Terra and GPT-6 Luna at High effort, and Gemini 4 Argon at Medium.

Every configuration receives the original policy, request and selected tool schemas, and nothing else: no hidden checks, seed contents, human hints or review notes. Each task gets one attempt with at most 20 agent iterations and 65{,}536 output tokens per turn. Tool mutations execute once and are never replayed automatically; retries apply to model requests only and are logged. Terminal results are written atomically beside an fsynced event journal, so completed failures and errors are kept and an interrupted run resumes without re-executing finished tasks. The GPT campaign reuses 182 earlier attempts and adds 1,765, and the Gemini campaign reuses 100 and adds 549; result and journal hashes link each reuse, and a reused attempt counts once. Before outcomes are joined, the analysis verifies task-configuration hashes, seed hashes and model settings, and refuses joins that would mix revised tasks with original attempts.

\subsection{Statistics}
Errors count as non-passes in every rate and are categorized separately. Intervals are nominal 95\% task bootstraps with 2,000 draws; nested populations and paired contrasts resample task identifiers jointly. Paired tests are exact McNemar tests with Holm adjustment over one declared exploratory family: all 45 pairs of the ten complete configurations on $\approved$. A domain-standardized rate weights within-domain approved rates by public domain proportions; it adjusts domain mix and nothing else.

\section{Results}
\subsection{Overall Comparison}
The original paper~\cite{enterpriseops} reports three-run average success for its model panel on the full task set, with per-domain tables, a cost-versus-success plot and refusal rates on infeasible tasks. It reports no paired tests, no rate of stopping without action on feasible tasks, and no human-verified subset. We do not repeat its analyses; the subsections below are the comparisons it could not make. Our rates use one attempt and a 20-iteration cap and are not comparable with its averages.

\begin{figure*}[t]
\centering
\includegraphics[width=0.92\textwidth]{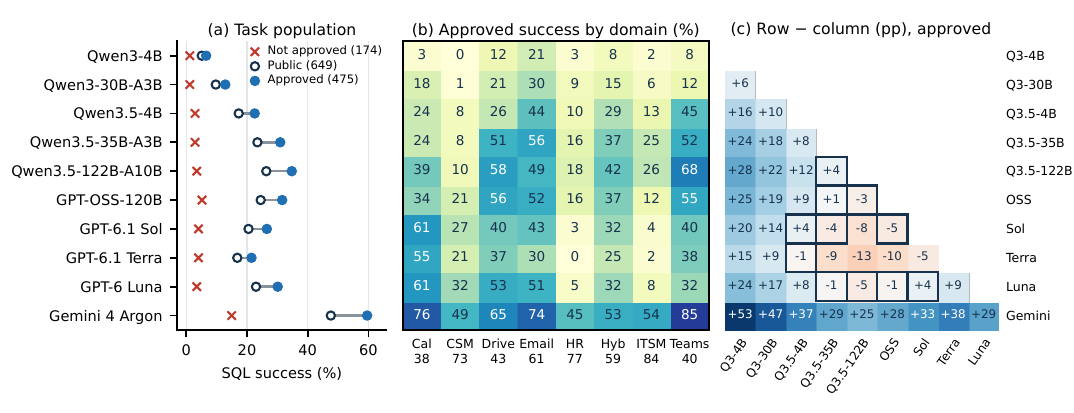}
\caption{Ten complete configurations. (a) SQL success on the public release, the approved cohort and the 174 non-approved tasks. (b) Approved success by domain; column labels give task counts. (c) Paired difference on approved originals for all 45 pairs, row minus column; boxed cells are the 11 pairs not separated by an exact McNemar test after Holm adjustment. Intervals in (c) are in the artifact.}
\label{av:overview}
\end{figure*}

Table~\ref{av:main} and Fig.~\ref{av:overview} summarize the ten complete configurations. Every one scores higher on $\approved$ than on $\public$, by 1.4 to 12.0 percentage points (pp). Domain mix does not explain this: standardizing to public domain proportions moves each rate by at most 1.05 pp. The difference is a population-selection association, not an improvement in agent behavior or the effect of removing defects. Gemini 4 Argon leads every other configuration by 24.8 pp or more and in every domain.

\begin{table*}[t]
\caption{Ten complete configurations on identical saved attempts. Errors count as non-passes. $\Delta$ is approved minus public with a nested task-bootstrap interval. ``Zero-tool'' counts approved tasks that ended normally without a tool call. Usage is estimated at recorded campaign rates for API configurations.}
\label{av:main}
\centering\footnotesize
\begin{tabular}{@{}lrrrrcrrrrr@{}}
\toprule
 & \multicolumn{2}{c}{Public (649)} & \multicolumn{2}{c}{Approved (475)} & & Not approved & Errors & Zero-tool & Usage & \$ per\\
Configuration & Pass & \% & Pass & \% & $\Delta$, pp [95\% CI] & pass /174 & /649 & /475 & (\$) & pass\\
\midrule
Qwen3-4B & 33 & 5.08 & 31 & 6.53 & 1.44 [0.72, 2.19] & 2 & 9 & 36 & -- & --\\
Qwen3-30B-A3B & 63 & 9.71 & 61 & 12.84 & 3.13 [2.20, 4.14] & 2 & 19 & 36 & -- & --\\
Qwen3.5-4B & 112 & 17.26 & 107 & 22.53 & 5.27 [3.85, 6.66] & 5 & 9 & 5 & -- & --\\
Qwen3.5-35B-A3B & 152 & 23.42 & 147 & 30.95 & 7.53 [5.98, 9.23] & 5 & 12 & 3 & -- & --\\
Qwen3.5-122B-A10B & 171 & 26.35 & 165 & 34.74 & 8.39 [6.72, 10.18] & 6 & 9 & 3 & -- & --\\
GPT-OSS-120B (High) & 159 & 24.50 & 150 & 31.58 & 7.08 [5.38, 8.88] & 9 & 13 & 45 & -- & --\\
GPT-6.1 Sol (High) & 133 & 20.49 & 126 & 26.53 & 6.03 [4.60, 7.46] & 7 & 8 & 103 & 21.61 & 0.162\\
GPT-6.1 Terra (High) & 109 & 16.80 & 102 & 21.47 & 4.68 [3.30, 6.16] & 7 & 7 & 92 & 11.49 & 0.105\\
GPT-6 Luna (High) & 149 & 22.96 & 143 & 30.11 & 7.15 [5.62, 8.77] & 6 & 7 & 43 & 1.74 & 0.012\\
Gemini 4 Argon (Medium) & 309 & 47.61 & 283 & 59.58 & 11.97 [9.64, 14.45] & 26 & 14 & 2 & 51.41 & 0.166\\
\bottomrule
\end{tabular}
\end{table*}

\subsubsection{Most mid-table differences are not established}
Of the 45 paired contrasts on $\approved$ (Fig.~\ref{av:overview}c), 11 fail the adjusted test, including nine of the ten pairs among the five configurations that score between 26.5\% and 34.7\%. Marginal rates hide how much the verdicts differ: Luna leads Sol by 17 tasks, but 43 tasks are passed only by Luna and 26 only by Sol. A leaderboard would rank these five; the paired evidence does not, and one attempt per task does not measure rerun variance.

\subsubsection{Generation outweighs size among open models}
Qwen3.5-4B exceeds the older Qwen3-30B by 9.7 pp (77 against 31 discordant tasks, adjusted $p<0.001$) with a fraction of the parameters. Within a size class the generation gap is 16.0 pp (4B) and 18.1 pp (30B-class). These are contrasts between complete serving configurations, not isolated architecture effects.

\subsubsection{Domain strengths reverse}
Domain scores reverse some aggregate comparisons (Fig.~\ref{av:overview}b). GPT-OSS-120B passes 15 of 73 approved CSM tasks and Qwen3.5-122B passes seven. On ITSM the counts are 10 and 22 of 84. The three GPT API configurations pass 55--61\% of Calendar tasks and 0--8\% of HR and ITSM tasks. Qwen3.5-35B and Qwen3.5-122B pass 16\% and 18\% of HR tasks, respectively, and 25\% and 26\% of ITSM tasks.

\subsubsection{Stopping without acting}
On retained tasks, Sol ends 103 of 475 attempts normally without a single tool call, Terra 92, Luna 43 and Gemini 2 (Table~\ref{av:main}); none of these attempts passes. A zero-tool stop is a review cue and not a refusal label. It does not explain Luna's lead over Sol, since only two of the 43 Luna-only passes coincide with a zero-tool stop by Sol. A configuration that almost always acts earns more passes and more chances to satisfy a permissive oracle, which is why Gemini's 26 passes outside $\approved$ head the review queue.

\subsubsection{Cost per task}
\begin{figure}[t]
\centering
\includegraphics[width=0.92\columnwidth]{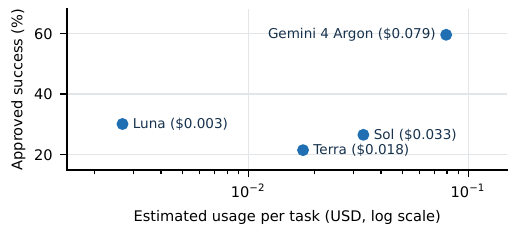}
\caption{Estimated usage per task on the full 649-task runs against success on approved originals, for the four API configurations. Usage is estimated at recorded campaign rates, including caching.}
\label{av:cost}
\end{figure}
Across the four API configurations (Fig.~\ref{av:cost}), estimated usage per task spans a factor of thirty. Luna costs about a twelfth of Sol per task and a seventh of Terra, and passes more approved tasks than either, significantly more than Terra; its lead over Sol is not established. Gemini passes about twice as many tasks as Luna at about thirty times the usage (\$51.41 against \$1.74 for the full run), so which is preferable depends on what a pass is worth. The original paper also found a cheaper model rivalling costlier ones; the paired tests here show which such claims hold. These are usage estimates, not invoices, and effort labels are provider settings, not matched budgets.

\subsection{Passes by Audit Disposition}
Table~\ref{av:accounting} joins the dispositions to all 6,490 attempts. The 174 tasks outside $\approved$ receive 75 passes in 1,740 attempts (4.3\%), against 1,315 in 4,750 (27.7\%) on $\approved$; 141 of the 174 are passed by no configuration. No configuration passes any of the 16 tasks coded as an evaluator defect (0/160), any of the 19 numeric-string tasks (0/190), any of the eight with a tool or capability gap (0/80), or any of the three with a seed-time SQL error (0/30). For the numeric-string group the explanation is mechanical: the comparison cannot succeed for any stored value the tools produce. Ten failures out of ten on every such task are consistent with oracle-level causes rather than with ten independent agent failures.

\begin{table}[t]
\caption{Top: review exclusions and unresolved tasks by recorded reviewer confidence, joined to ten configurations. Bottom: tasks by number of configurations that pass them.}
\label{av:confidence}
\centering\footnotesize\setlength{\tabcolsep}{3.2pt}
\begin{tabular}{@{}lrrr@{}}
\toprule
Recorded confidence & Tasks & Passes / attempts & $\geq$1\\
\midrule
Confirmed defect & 14 & 1 / 140 & 1\\
Precautionary & 68 & 25 / 680 & 14\\
Not stated & 30 & 4 / 300 & 2\\
\bottomrule
\end{tabular}

\vspace{4pt}
\begin{tabular}{@{}lrrrrrrrrrrr@{}}
\toprule
Passing & 0 & 1 & 2 & 3 & 4 & 5 & 6 & 7 & 8 & 9 & 10\\
\midrule
Retained & 119 & 90 & 61 & 50 & 41 & 27 & 24 & 25 & 17 & 11 & 10\\
Not retained & 141 & 18 & 4 & 5 & 2 & 2 & 0 & 1 & 0 & 1 & 0\\
\bottomrule
\end{tabular}
\end{table}

At least one configuration passes 33 of the 174 non-retained tasks. Nine configurations pass one precautionary exclusion whose cause remains unresolved. On 12 tasks with repeated assertion names, all 33 recorded passes satisfy every check, including those the upstream grader omits. These passes warrant review for both permissive oracles and overly conservative exclusions. Among the 14 tasks recorded as confirmed defects (Table~\ref{av:confidence}), only one receives a pass. Gemini 4 Argon passes an HR task labeled ambiguous. Its oracle may accept one of several plausible readings, or the diagnosis may be wrong.

Within $\approved$, 119 tasks (25.1\%) are passed by no configuration although each has a passing human execution, and only ten are passed by all ten. Before the strongest configuration was added the never-passed count was 178, so ``unsolved by the panel'' describes the panel as much as the task. Scores remain low after we set aside the 174 non-retained tasks in Table~\ref{av:accounting}. A passing human execution establishes one way to satisfy the checks. Undetected oracle defects could still cause individual failures by rejecting other valid solutions.

\subsection{Evaluator Correction and Attribution of the Score Change}
We use saved assertion values to examine two evaluator changes. On the 19 numeric-string tasks, we convert the expected strings to numbers before comparing them with stored numbers. We preserve all other checks. This reclassifies 36 of 190 failures as SQL passes. Gains range from one pass for Terra to nine for Gemini. No verdict changes on the other 630 tasks. This diagnostic establishes how the comparison affects SQL verdicts. Establishing whether the 36 attempts fulfilled the requests would require independent review.

On the 34 tasks with repeated assertion names, 329 of 340 attempts have paired verdicts. The upstream grader keeps only the last check under each name. Of its 36 passes, 33 pass every check and three fail an omitted check. Both rules reject the other 293 paired attempts. The 11 attempts without paired verdicts count as non-passes in the primary rates.

Because $\widehat S_m(\public)$ is a task-weighted mean over $\approved$ and the excluded categories, the selection difference decomposes exactly as $\Delta^{\mathrm{select}}_m=\sum_c (n_c/|\public|)\,[\widehat S_m(\approved)-\widehat S_m(c)]$. Table~\ref{av:attribution} gives the terms. Screening holds contribute 1.95 percentage points and confirmed review findings contribute 0.58 points to the mean gap of 6.27 points. Together they account for about two fifths of the gap. Precautionary decisions contribute 2.52 points and those without stated confidence contribute 1.22 points. Numeric comparison reduces the screening contribution to 1.40 points and the mean gap to 5.71 points.

\paragraph*{Sensitivity to task selection}
We add the 68 precautionary tasks and the 30 without recorded confidence to the 475 retained originals, keeping every original verdict fixed. These 98 tasks contribute 29 passes in 980 attempts. Mean success falls from 27.68\% (1,315/4,750) to 23.46\% (1,344/5,730) on the expanded set of 573 tasks. All ten configurations retain their observed rank.

\begin{table}[t]
\caption{Exact decomposition of approved-minus-public success by exclusion category, ten configurations. Contribution is $(n_c/649)[\widehat S(\approved)-\widehat S(c)]$ in pp.}
\label{av:attribution}
\centering\footnotesize\setlength{\tabcolsep}{3pt}
\begin{tabular}{@{}lrrrr@{}}
\toprule
 & & Passes / & \multicolumn{2}{c}{Contribution (pp)}\\
Excluded category & Tasks & attempts & mean & range\\
\midrule
Screening holds & 62 & 45 / 620 & 1.95 & 0.62--3.53\\
\quad numeric comparison & 62 & 81 / 620 & 1.40 & 0.32--2.24\\
Review: confirmed & 14 & 1 / 140 & 0.58 & 0.14--1.13\\
Review: precautionary & 68 & 25 / 680 & 2.52 & 0.38--4.86\\
Review: not stated & 30 & 4 / 300 & 1.22 & 0.30--2.45\\
\midrule
All excluded & 174 & 75 / 1,740 & 6.27 & 1.44--11.97\\
\bottomrule
\end{tabular}
\end{table}

\subsection{Ordering Under Task Resampling}
The ten configurations have the same observed ordering on $\public$ and $\approved$ (Kendall $\tau=1$). We resample public task identifiers and recompute the two rankings within each draw. The rankings agree with each other in 57.8\% of 2,000 draws (mean $\tau=0.98$, 2.5th percentile 0.91). The leader is the same in every draw. Disagreements arise among adjacent mid-table configurations separated by a few tasks. This bootstrap measures sensitivity to task composition. Estimating run-to-run variation requires repeated executions.

\subsection{Oracle Semantics and Near Misses}
The three disagreements between the upstream and all-check verdicts occur on two held CSM tasks in local runs. All paired verdicts agree on $\approved$ and across the API runs.

Among graded non-passes on $\approved$, 937 of 3,414 (27.4\%) fail exactly one recorded assertion. On screening holds the share is 50 of 533 (9.4\%). A single failed assertion can indicate either an incomplete oracle or a nearly correct agent. These attempts provide a starting point for semantic review.

\subsection{Errors and Harness Attribution}
Across 3,894 local attempts, 71 end in an error (28 model-phase, 25 setup, 18 verification); the 17 inside $\approved$ are all model-phase. Gemini 4 Argon ends 14 attempts in an error, five of them provider rejections of a tool schema. Those stay as non-passes, because repairing a schema adapter changes the action contract the model sees and must be versioned as a new configuration. An error-free denominator would hide compatibility costs and give each configuration a different population; counting every error as a reasoning failure hides the opposite distinction, so we keep the error phase beside the binary outcome.

\section{Lessons for Oracle and Harness Design}
\paragraph*{Pre-execution oracle sanity checks}
Three inexpensive controls would have caught most mechanically detectable faults here before any model run: executing every assertion on the untouched seed, type-checking expected values against column types, and rejecting duplicate assertion names. The numeric-string and overwritten-check groups together cover 51 of the 62 screening holds.

\paragraph*{Bind identity and multiplicity}
Final-state assertions written as independent existence checks admit states assembled from several records. An oracle for ``update the case'' should name the resource, assert the conjunction on that resource, and bound the count of matching records. Each such oracle should ship with at least one negative state that it must reject.

\paragraph*{Derive expected encodings from the tools}
An expected value that the exposed tools cannot store is an incomplete oracle regardless of intent. Generating expected encodings by executing the reference action through the same tools removes the class.

\paragraph*{Version selection, reclassification and repair separately}
Record the task list, evaluator version and task revisions separately. Selection can reuse existing verdicts. Reclassification requires enough evidence to apply the revised check. A changed task requires a new execution.

\section{Limitations}
\paragraph*{Construct}
Human workers could inspect assertion names and pass/fail feedback and make up to four submissions each. Models had one attempt without feedback. The human runs establish satisfiability under that protocol. We lack independent judgments of whether every passing session fulfilled the request and policy. The duplicate-record counterexample shows how an invalid solution can pass. Estimating how often incomplete or incorrect agent solutions pass would require independent review of a probability sample of passing trajectories. We cannot identify which public tasks were intentionally infeasible, so an unchanged-seed pass prompts review.

\paragraph*{Internal}
Some reviewers had seen earlier flags when reproducing reported issues. This limits the evidence for independent agreement. Selection may remove difficult valid tasks, especially when the cause of failure remains uncertain. The sensitivity analysis quantifies how including these tasks affects scores. The model panel and some hypotheses evolved after early observations, so we treat the adjusted tests as exploratory.

\paragraph*{External}
Every quantitative result here is about one release of \EOG\ under one harness with one attempt per task and configuration. Pass rates, the model ordering and the size of the selection difference may change with reruns, tool-interface handling or another benchmark's design, and ten configurations do not substitute for replication. What we expect to carry over to other stateful-agent benchmarks is the method and the fault mechanisms, which follow from final-state assertion design in general; their frequency elsewhere is untested. Provider aliases, caching and tool-schema handling change over time. The environments are synthetic, and nothing here certifies behavior in a production deployment.

\paragraph*{Interests}
The audit was run by an organization that provides human-data services. That interest does not make its labels correct, which is one reason every disposition is tied to inspectable evidence.

\section{Conclusion}
Human executions and controlled counterexamples exposed contradictory SQL requirements, duplicate records that satisfy independent checks and encodings the tools cannot produce. Restricting the evaluation to 475 retained originals raised all ten configurations' scores. Restoring 98 tasks with uncertain diagnoses reduced the mean score while preserving the observed ranking. Eleven of 45 paired comparisons fell short of significance after adjustment. Changing a numeric comparison reclassified 36 failures as SQL passes on identical attempts. These results show why benchmark maintainers should document task selection, evaluator changes and task repairs separately. Independent review of passing trajectories remains necessary to measure how often SQL success reflects fulfillment of the request.

\section*{Data Availability}
We provide task and seed hashes, audit decisions, outcomes for all 6,490 attempts and code to reproduce the scores, sensitivity analysis and paired tests at \url{https://github.com/xCaWO4x/oracle-audit-artifact}. We withhold worker traces and review notes to protect participant privacy.
\IEEEtriggeratref{11}
\bibliographystyle{IEEEtran}
\bibliography{references}
\end{document}